\documentclass[conference]{IEEEtran}
\IEEEoverridecommandlockouts

\usepackage{amsthm}
\theoremstyle{remark}
\newtheorem{remark}{Remark}

\usepackage{cite}
\usepackage{amsmath,amssymb,amsfonts}
\usepackage{graphicx}
\usepackage{textcomp}
\usepackage{xcolor}
\usepackage{hyperref}
\usepackage{makecell}
\usepackage{multirow}
\usepackage{booktabs}
\usepackage{soul}

\usepackage{algorithm}
\usepackage[indLines]{algpseudocodex}

\def\BibTeX{{\rm B\kern-.05em{\sc i\kern-.025em b}\kern-.08em
    T\kern-.1667em\lower.7ex\hbox{E}\kern-.125emX}}
\begin{document}

\title{Communication-Free Formation-Aware Safe Navigation for Leader-Follower Formations
}

\author{\IEEEauthorblockN{Henry Chang, Navneet Kaur, and  Santosh Devasia}}

\maketitle

\begin{abstract}
This article develops a safe navigation framework for robotic formations around obstacles without requiring communication-based coordination among robots.
Such communication-free approaches are needed for heterogeneous formations with limited communication capabilities, ad-hoc formations without reliable communication infrastructure, or formations operating under security or jamming constraints that prevent inter-robot communication.
The challenge is that obstacle avoidance is a system-level safety problem: without communication, robots cannot reliably exchange the state, perception, and decision information needed to coordinate avoidance maneuvers.
To address this challenge, this article proposes a communication-free leader-follower framework in which a capable leader is responsible for the formation-aware, system-level safety, while the followers focus on cohesively maintaining the formation. 
Comparative simulation and experimental results demonstrate collision-free navigation of a four-robot platoon through formation-aware planning and cohesive formation tracking. 
\end{abstract}


\section{Introduction}

Multi-robot navigation tasks arise in a wide range of 
applications, including warehouse automation, autonomous 
transportation, and search-and-rescue operations. In these applications, formations become necessary when the spatial arrangement of the robots is itself relevant to the mission. For example, robots can maintain a prescribed relative geometry to satisfy operational requirements in warehouse inventory \cite{moreira2024controlling}, dynamically select or reconfigure formations to accommodate environmental constraints \cite{yu2015autonomous}, travel in platoon or V-shaped formations to improve transportation and energy efficiency \cite{fiengo2019distributed,beaver2024constraint}, or adopt sensing-objective-driven spatial configurations to improve environmental coverage and spatial-field estimation \cite{benevento2020multi}.
Navigation of robotic formations in  cluttered environments seeks to preserve  the spatial organization while avoiding obstacles. Existing strategies commonly address this challenge through individual robot-level avoidance, coordinated formation-level maneuvering, or temporary formation splitting followed by reformation \cite{zhou2016,elkilany2021,chen2010,yasin2021}.
However, these strategies often require communication-based coordination, shared perception, or sufficiently capable onboard computation across the team. Such requirements make current safe navigation around obstacles difficult to deploy in heterogeneous formations where not all robots possess comparable perception, communication, or computation capabilities \cite{ferraro2023multi}, in ad-hoc formations without reliable communication infrastructure \cite{gielis2022critical, zavlanos2013network}, or in environments where security or jamming concerns prevent inter-robot communication \cite{akram2017security, van2023vehicular}.

To address the challenge of communication-free safe navigation of formations, this article proposes a leader-follower framework in which a capable leader is responsible for the formation-aware,  system-level safety, while the followers focus on maintaining the formation. 
Specifically, the leader, assumed to have sufficient onboard sensing or prior knowledge of obstacle motion, performs formation-aware safe planning using model predictive path integral (MPPI) \cite{williams2017model} with control barrier functions (CBFs) \cite{ames2016control}, while a cohesive formation is maintained by the followers employing a Delayed Self-Reinforcement (DSR) \cite{devasia2020cohesive} method to closely track its neighboring agents in the formation.
These two components are complementary: the leader explicitly accounts for the predicted motion of the follower formation against perceived obstacles, while cohesive tracking reduces the follower spatiotemporal exposure to hazards beyond the leader’s local safety constraints. 

\begin{figure}[!t]
  \includegraphics[width=1.0\linewidth]{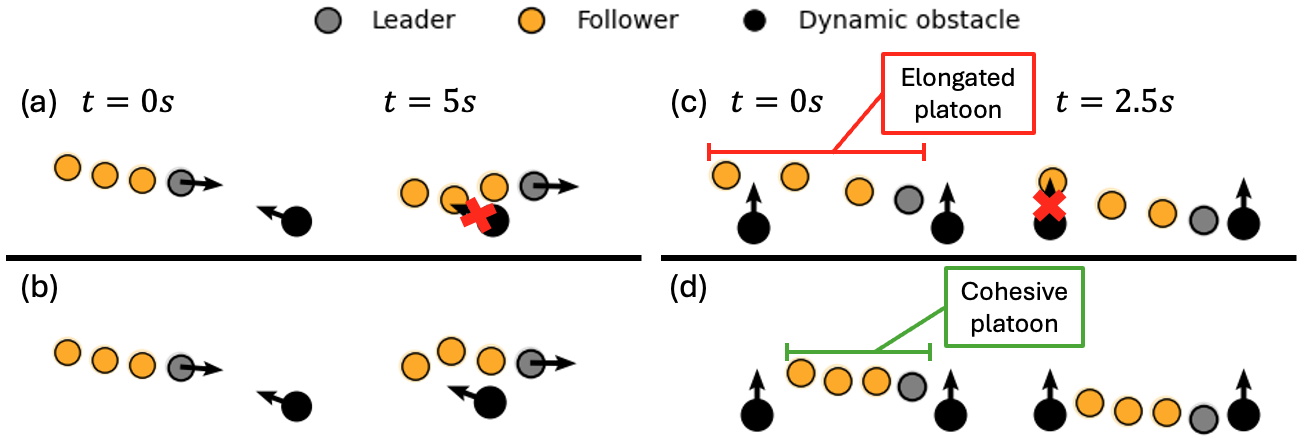}
  \centering

  \caption{Illustration of collision risk in leader-follower formation navigation. (a) Without accounting for follower occupancy, the leader's planned trajectory can create a system-level collision hazard for the followers. (b) The leader can mitigate this risk through formation-aware planning, generating a trajectory that leaves sufficient clearance for the formation. 
   (c) Even with the formation-aware planning, poor formation tracking  may still lead to follower collision with the obstacle. (d) System-level safety therefore requires both formation-aware leader planning and cohesive follower tracking.
  } 
    \label{fig: problem_statement}
\end{figure}

Collision avoidance in multi-robot systems is often addressed while preserving coordinated swarm or formation motion. Existing methods allow local deviations around obstacles \cite{zhou2016}, combine formation control and obstacle avoidance through decentralized potential fields \cite{elkilany2021}, or reconfigure the team by morphing the formation or dividing it into subgroups \cite{yasin2021,deng2025}.
Reconfiguration requires communication to convey decisions about when to split the team, how to coordinate the subgroups, and when to restore the formation, increasing the planning and coordination required from the robots. In contrast, for communication-free situations, the proposed leader-follower framework assigns the formation-aware navigation planning to the leader while the followers only focus on maintaining their prescribed relative positions using local measurements \cite{dehghani2016,doodeman2025}. Because the leader evaluates candidate trajectories based on the formation's required clearance, it can reject paths that are safe for the leader but unsafe for the robots in the formation without requiring independent obstacle avoidance planners for the followers.


It is noted that time-varying CBFs have been used for dynamic-obstacle avoidance \cite{huang2023obstacle}, while discrete-time barrier conditions and spatiotemporal tubes allow safety to be evaluated over a prediction horizon or prescribed time interval \cite{yin2023shield,das2025spatiotemporal}. These methods constrain the future state of the controlled system but do not explicitly represent the positions that a trailing formation will occupy. The proposed framework instead predicts the follower positions associated with each candidate leader trajectory and incorporates them into the leader's safety evaluation, hence allowing rejection of trajectories that are safe for the leader but unsafe for a follower.

Similarly, multi-agent CBF methods commonly enforce pairwise safety constraints at individual robots \cite{wang2016} or distribute barrier constraints among the agents \cite{butler2024,mestres2024}. Barrier-based controllers have also been used for collision avoidance and formation maintenance in leader-follower systems \cite{tang2023}.
Similarly, CBFs have been combined with path-integral and MPPI control using stochastic barrier constraints \cite{tao2022}, discrete-time penalties and safety filters \cite{yin2023shield}, 
composite barriers \cite{rabiee2025}, and high-order CBFs \cite{rozewicz2025safe}.  These approaches generally assign safety constraints to individual agents or distribute them across the team. In contrast, in the proposed framework, the expected follower positions, e.g., for each sampled leader trajectory, are incorporated directly into the leader's obstacle-avoidance barrier functions, allowing follower safety to influence the leader's control action without requiring environment-aware CBF controllers for each follower. In this sense, for sampling-based approaches, platoon safety is considered by the leader during MPPI trajectory generation.


Finally, leader-follower formations can be maintained using communicated states or local relative and bearing measurements \cite{dehghani2016,doodeman2025}. In predecessor-following platoons, constant-spacing control based on local information can amplify tracking errors. Communication can address this problem but introduces sensitivity to delays and losses, while variable spacing changes the platoon length. To address precision follower positioning in the absence of communication, the   proposed framework uses DSR-based current and delayed local information to improve constant-spacing tracking~\cite{Chang_2026,lin2023constant}. Since DSR keeps the followers near their expected positions,  the leader can utilize the expected follower positions  in its obstacle constraints.

The main contributions of this work are as follows:
\begin{enumerate}
    \item A formation-aware MPPI planner with CBFs that enables the leader to generate system-level safe trajectories around moving obstacles, while followers focus on maintaining the formation (using predecessor observations) without having to consider obstacle avoidance.

    \item Simulation-based quantification of reduction in collisions and obstacle-traversal time with the use of formation-aware planning and cohesive formation tracking.
    \item Experimental validation on a four-robot TurtleBot3 Burger platoon, showing that formation-aware planning with cohesive follower tracking enables collision-free passage among multiple clustered obstacles.
    \end{enumerate}

\section{Proposed Method}

\subsection{Spatiotemporal Formation Occupancy}
\label{subsec:spatiotemporal_formation_occupancy}
Consider a leader-follower robotic formation with one leader and $N_f$ followers. At time index $k$, the leader evolves according to the nonlinear
discrete-time system
\begin{align}
    \mathbf{x}_{k+1}
    =
    f(\mathbf{x}_k,\mathbf{u}_k),
    \label{eq:leader_discrete_dynamics}
\end{align}
where $\mathbf{x}_k\in\mathbb{R}^{n_x}$ denotes the full leader state, including the position $\mathbf{p}_k\in\mathbb{R}^{n_p}$ ($n_p\leq n_x$), as well as any additional state variables, and $\mathbf{u}_k\in\mathbb{R}^{n_u}$ denotes the control input. Each follower $i\in\{1,\ldots,N_f\}$ evolves according to the dynamics,
\begin{align}
    \mathbf{x}_{i,k+1}
    =
    f(\mathbf{x}_{i,k},\mathbf{u}_{i,k}).
    \label{eq:follower_discrete_dynamics}
\end{align}
The local formation, for each robot $i$, is  specified as a known graph. Let $\mathcal{N}_i$ denote the neighbor set of follower $i$; then the virtual desired position can be defined as
\begin{align}
    \mathbf{p}^{\mathrm{des}}_{i,k}
    =
    \frac{1}{|\mathcal{N}_i|}
    \sum_{\ell\in\mathcal{N}_i}
    \left(
    \mathbf{p}_{\ell,k}
    +
    \mathbf{d}_{i\ell}
    \right),
    \label{eq:neighbor_average_desired_position}
\end{align}
where $\mathbf{d}_{i\ell}$ is the desired relative offset of follower $i$ with respect to neighbor $\ell$. 
In particular, the desired formation position $  \mathbf{p}^{\mathrm{des}}_{i,k}$ of follower $i$ can be related to the leader's position $  \mathbf{p}_k$  as an offset ${\mathbf{d}}_{i,k}$
\begin{align}
    \mathbf{p}^{\mathrm{des}}_{i,k}
    =
    \mathbf{p}_k
    +
    {\mathbf{d}}_{i,k},
    \label{eq_desired_follower_position_SD}
\end{align}
where the offset ${\mathbf{d}}_{i,k}$ for a rigid formation (such as a V-formation) has the form
\begin{align}
 {\mathbf{d}}_{i,k} = \mathbf{R}_{i,k}\bar{\mathbf{d}}_i,
    \label{eq_desired_follower_position_1_SD}
\end{align}
where $\bar{\mathbf{d}}_i \in \mathbb{R}^{n_p}$ is the relative offset of follower $i$ with respect to the leader, and $\mathbf{R}_{i,k}\in\mathbb{R}^{n_p\times n_p}$ specifies the rotation applied to this offset according to the leader's orientation. 
In contrast, for a spatially non-rigid platoon, the  offset ${\mathbf{d}}_{i,k}$ (estimated by the leader based on its speed $v_{L,k}$)  is given by 
\begin{align}
 {\mathbf{d}}_{i,k} = 
  \mathbf{p}_{k-iq_k} - \mathbf{p}_{k},
    \label{eq_desired_follower_position_2_SD}
\end{align}
where the time-index offset $q_k \in \mathbb{N}_{>0}$ is defined as
\begin{align}
q_k &=
\left\lceil
\frac{d_s + d(v_{L,k})}
{\max(v_{L,k}, v_{\min})\Delta t}
\right\rceil,
\label{eq_time_index_offset}
\end{align}
where $\lceil\cdot\rceil$ denotes rounding up to the nearest integer,
$v_{L,k}$ denotes the leader's speed at time step $k$,
$d_s$ is the nominal inter-robot spacing,
$d(v_{L,k})$ is the velocity-dependent spacing adjustment,
$v_{\min}>0$ is the minimum speed threshold
used to avoid division by zero, and $\Delta t $ is the sampling period for the leader's planning.
The resulting time-index offset determines the estimated longitudinal separation of follower $i$ along the leader's path. Therefore, Eq.~\eqref{eq_desired_follower_position_SD} results in 
\begin{align}
    \mathbf{p}^{\mathrm{des}}_{i,k}
    =
     \mathbf{p}_k
    + \left(   \mathbf{p}_{k-iq_k} -   \mathbf{p}_k \right) ~~  = ~
    \mathbf{p}_{k-iq_k}
    \label{eq_platoon_follower_position}
\end{align}
for the non-rigid platoon formation, and 
\begin{align}
    \mathbf{p}^{\mathrm{des}}_{i,k}
    =
    \mathbf{p}_k
    +
    \mathbf{R}_{i,k}\bar{\mathbf{d}}_i,
    \label{eq:desired_follower_position}
\end{align}
for the general rigid formation case. Under maintained formation tracking, the actual follower position satisfies $\mathbf{p}_{i,k} \approx \mathbf{p}^{\mathrm{des}}_{i,k}$.

\vspace{0.1in} 
\noindent 
\underline{Safety condition:}
Let $\mathbf{p}^o_j(t)$ denote the position of obstacle $j$ at time $t$, and at time index $k$, the corresponding obstacle position is
\begin{align}
    \mathbf{p}^o_{j,k}
    =
    \mathbf{p}^o_j(t_k),
    \quad
    t_k = t_0 + k\Delta t ,
    \label{eq:discrete_obstacle_position}
\end{align}
where $t_0$ is the current planning time. The safety condition for follower $i$ and obstacle $j$ is
\begin{align}
    \left\|
    \mathbf{p}_{i,k}
    -
    \mathbf{p}^o_{j,k}
    \right\|_2
    \geq
    R_{j}, ~\quad  0 \le k \le K
    \label{eq:follower_obstacle_safety_condition}
\end{align}
where $R_{j} = r_{\mathrm{rob}}+r^o_j > 0$. 
Here, $r^o_j$ denotes the required separation distance between the center of obstacle $j$ and the outer boundary of each follower.  
Each follower is modeled to lie in a circle of radius $r_{\mathrm{rob}}$, which may include an additional safety margin to account for unmodeled tracking errors.
%
%
$K$ is the time horizon for safety evaluation.
Substituting Eq.~\eqref{eq_desired_follower_position_SD} gives
\begin{align}
    \left\|
    \mathbf{p}_k
    +
    {\mathbf{d}}_{i,k}
    -
    \mathbf{p}^o_{j,k}
    \right\|_2
    \geq
    R_{j}.
    \label{eq:rigid_follower_obstacle_constraint}
\end{align}

\begin{figure}[!t]
  \includegraphics[width=0.75\linewidth]{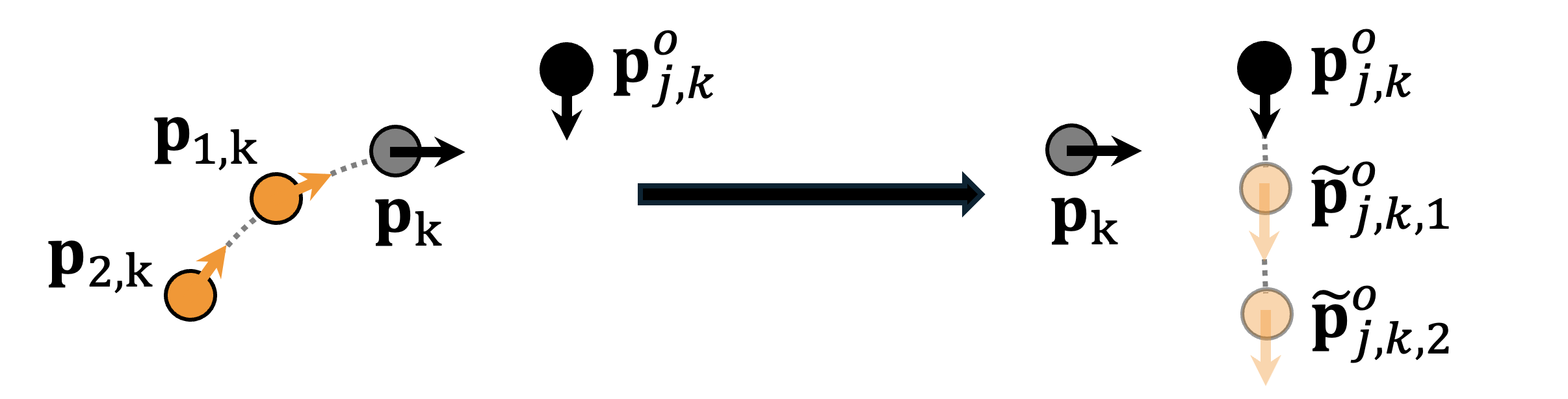}
  \centering

  \caption{ Illustration of virtual obstacles (VOs, semi-transparent orange) generated from spatiotemporal formation occupancy from the leader's perspective. The  constraint for the platoon in Eq.~\eqref{eq:leader_virtual_obstacle_constraint_platoon} requires the leader to avoid the predicted obstacle positions $\tilde{\mathbf{p}}^o_{j,k,i}$ to ensure system-level safety.
  }
    \label{fig:formation_occupancy}
\end{figure}

\vspace{0.1in} 
\noindent\underline{Safety conditions using virtual obstacles (VOs):} For a platoon, the safety condition in Eq.~\eqref{eq:rigid_follower_obstacle_constraint} can be rewritten, using Eq.~\eqref{eq_desired_follower_position_2_SD}, as  
\begin{align}
    \left\|
    \mathbf{p}_k
    -
    \left(
    \mathbf{p}^o_{j,k}
    -
    \left( 
     \mathbf{p}_{k-iq_k} -   \mathbf{p}_k
    \right) 
    \right)
    \right\|_2
    =  \left\|
  \mathbf{p}_{k-iq_k}
    -
    \mathbf{p}^o_{j,k}
    \right\|_2 
    \geq
    R_{j}
    \label{eq_leader_virtual_obstacle_platoon}
\end{align}
over the planning horizon $0 \le k \le K$ for all followers $1 \le i \le N_f$.
%
%
%
%
%
%
The condition in Eq.~\eqref{eq_leader_virtual_obstacle_platoon} is estimated by the leader (based on leader's speed at $k$) as 
\begin{align}
 \left\|
  \mathbf{p}_{k}
    -
    \mathbf{p}^o_{j,k+iq_k}
    \right\|_2 
    \geq
    R_{j} \label{eq_leader_virtual_obstacle_platoon_revised}
\end{align}
However, for negative indices $-iq_k \le k < 0$, the corresponding leader
positions belong to the already traversed portion of the trajectory. 
Each of
these constraints would be previously evaluated, approximately, at a nonnegative
prediction index 
in an earlier receding-horizon control iteration. 
Therefore, if the platoon
is collision free in all prior time steps,  
then the collision check in Eq.~(14) needs to be performed only for future time steps $0\le k\le K$, which depends on VO
centered at
%
%
%
%
\begin{align}
    \tilde{\mathbf{p}}^o_{j,k,i}
    =
    \mathbf{p}^o_{j,k+iq_k}, 
    \label{eq:temporal_virtual_obstacle}
\end{align}
resulting in the requirement, for 
$1\le i \le N_f$, and $0 \le k \le K$, 
\begin{align}
        \left\|
    \mathbf{p}_k
    -
 \tilde{\mathbf{p}}^o_{j,k,i}
    \right\|_2 
    = 
            \left\|
    \mathbf{p}_k
    -
\mathbf{p}^o_{j,k+iq_k}
    \right\|_2 
    \geq
    R_{j}.   \label{eq:leader_virtual_obstacle_constraint_platoon}
\end{align}
as illustrated in 
Fig.~\ref{fig:formation_occupancy}.

\begin{remark}[Safety condition for rigid formations] 
For  rigid formations, the follower-obstacle safety condition turns into an equivalent leader constraint, where the leader avoids a spatial VO centered at the current position $\mathbf{p}^o_{j,k}$ of each obstacle,  $j$, i.e., 
\begin{align}
    \tilde{\mathbf{p}}^o_{j,k,i}
    &=
    \mathbf{p}^o_{j,k}
    -
    \mathbf{R}_{i,k}\bar{\mathbf{d}}_i
    \label{eq:spatial_virtual_obstacle}
\end{align}
for all followers $1 \le i \le N_f$.
Thus, the safety condition for a rigid-formation in Eq.~\eqref{eq:rigid_follower_obstacle_constraint} can be rewritten, for all followers $1 \le i \le N_f$,  using Eq.~\eqref{eq_desired_follower_position_1_SD}, as follows (further details in~\cite{Henry_phd_2026}):  
\begin{align}
    \left\|
    \mathbf{p}_k
    -
    \left(
    \mathbf{p}^o_{j,k}
    -
    \mathbf{R}_{i,k}\bar{\mathbf{d}}_i
    \right)
    \right\|_2
    = 
        \left\|
    \mathbf{p}_k
    -
 \tilde{\mathbf{p}}^o_{j,k,i}
    \right\|_2 
    \geq
    R_{j}. \label{eq:leader_virtual_obstacle_constraint}
\end{align}
\end{remark}
\noindent 

\noindent 
The proposed spatiotemporal formation occupancy converts follower safety requirements into  VO constraints that need to be avoided during leader planning, which are incorporated into the CBF-MPPI formulation in the following.

\subsection{Formation-Aware CBF-MPPI Planning}
At each iteration, the leader plans for the entire formation using MPPI by approximately solving the finite-horizon optimization problem
\begin{align}
    \min_{\mathbf{U}} \quad
    & J(\mathbf{X},\mathbf{U})
    \label{eq:mppi_optimization}
\end{align}
subject to the leader dynamics in Eq.~\eqref{eq:leader_discrete_dynamics}.
The predicted state and control sequences are denoted by
$\mathbf{X} = \left[ \mathbf{x}_0^T, \mathbf{x}_1^T, \ldots, \mathbf{x}_K^T \right]^T,
\mathbf{U} = \left[ \mathbf{u}_0^T, \mathbf{u}_1^T, \ldots, \mathbf{u}_{K-1}^T \right]^T,$ and $u_{-1}$ denotes the previously applied command. 
The finite-horizon trajectory cost is defined as
\begin{align}
    J(\mathbf{X},\mathbf{U})
    &=
    \sum_{k=0}^{K-1}
    \Big[
    \mathbf{e}_k^{\top}\mathbf{Q}\mathbf{e}_k
    +
    \mathbf{u}_k^{\top}\mathbf{R}\mathbf{u}_k
    +
    \Delta\mathbf{u}_k^{\top}\mathbf{R}_{\Delta}\Delta\mathbf{u}_k
    \Big] \notag\\
    &+
    \mathbf{e}_K^{\top}\mathbf{Q}_f\mathbf{e}_K
    +
    J_{\mathrm{cbf}}(\mathbf{X}),
    \label{eq:total_mppi_cost}
\end{align}
where $\mathbf{e}_k = \mathbf{x}_k - \mathbf{x}_{g,k}$,
with $\mathbf{x}_{g,k}$ denoting the look-ahead tracking goal; 
$\Delta\mathbf{u}_k = \mathbf{u}_k-\mathbf{u}_{k-1}$; $\mathbf{Q}\succeq 0$, $\mathbf{Q}_f\succeq 0$, $\mathbf{R}\succ 0$, and $\mathbf{R}_{\Delta}\succeq 0$ are weighting matrices; $J_{\mathrm{cbf}}$ is the penalty using discrete-time control barrier functions (DCBF).

\subsubsection{Discrete-Time CBF Safety Penalty}

Let $h:\mathbb{R}^{n_x}\rightarrow\mathbb{R}$ be a Lipschitz continuous function, which defines the safe set $\mathcal{C}\subseteq\mathcal{D}\subset\mathbb{R}^{n_x}$ as
\begin{align}
    \mathcal{C}
    :=
    \{\mathbf{x}\in\mathcal{D}\mid h(\mathbf{x})\geq 0\}.
    \label{eq:dcbf_safe_set}
\end{align}
Let $\mathcal{U}$ denote the set of feasible controls. The function $h$ is a DCBF for system if, for all $\mathbf{x} \in \mathcal{D}$, there exists a control $\mathbf{u} \in \mathcal{U}$, such that, 
\begin{align}
    h(f(\mathbf{x},\mathbf{u})) - h(\mathbf{x}) \ge - \alpha\big(h(\mathbf{x})\big)
    \label{eq:dcbf}
\end{align}
where $\alpha:\mathbb{R}\rightarrow\mathbb{R}$ is an extended class-$\mathcal{K}$ function.
The DCBF forward-invariance property states that if $\mathbf{x}_0\in\mathcal{C}$ and Eq.~\eqref{eq:dcbf} is satisfied at every prediction step, then $\mathbf{x}_k\in\mathcal{C}$ for all $k\geq 0$ \cite{yin2023shield,ahmadi2019safe}.
For formation-aware planning via the spatiotemporal formation occupancy, the DCBF is defined over the leader state
\begin{align}
    h_{j,i}(\mathbf{x}_k,t_k)
    &=
    \left\|
    \mathbf{p}_k
    -
    \tilde{\mathbf{p}}^o_{j,k,i}
    \right\|_2^2
    -
    R_{j}^2,
    \label{eq:follower_aware_dcbf_safety_function}
\end{align}
such that $h_{j,i}(\mathbf{x}_k,t_k) \ge 0$ if and only if the leader maintains a safe distance $R_j$ from each obstacle $j$ and its corresponding formation-induced virtual obstacles $\tilde{\mathbf{p}}^o_{j,k,i}$. With $\alpha(r)=\gamma r$, $\gamma\in(0,1)$, Eq.~\eqref{eq:dcbf} becomes
\begin{align}
    h_{j,i}(\mathbf{x}_{k+1},t_{k+1})
    &\geq
    (1-\gamma)h_{j,i}(\mathbf{x}_k,t_k).
    \label{eq:follower_aware_discrete_cbf_condition}
\end{align}
The corresponding state-dependent violation is defined as
\begin{align}
    &c_{j,i}(\mathbf{x}_k,\mathbf{x}_{k+1},t_k)
    \nonumber\\
    &=
    \max\left\{
    (1-\gamma)h_{j,i}(\mathbf{x}_k,t_k)
    -
    h_{j,i}(\mathbf{x}_{k+1},t_{k+1}),
    0
    \right\},
    \label{eq:follower_aware_cbf_violation}
\end{align}
which is positive only when Eq.~\eqref{eq:follower_aware_discrete_cbf_condition} is violated. Thus, the formation-aware DCBF cost in Eq.~\eqref{eq:total_mppi_cost} is written as
\begin{align}
    J_{\mathrm{cbf}}(\mathbf{X})
    &=
    \rho_{\mathrm{cbf}}
    \sum_{j=1}^{N_o}
    \sum_{k=0}^{K-1}
    \sum_{ i=0}^{N_f}
    c_{j,i}(\mathbf{x}_k,\mathbf{x}_{k+1},t_k),  \label{eq:follower_aware_cbf_soft_penalty}
\end{align}
where $i=0$ is for the leader obstacle avoidance, $N_o$ is the number of obstacles and $\rho_{\mathrm{cbf}}>0$ is the violation weight. 

\subsubsection{Monte-Carlo Sampling and Control Update}
The optimal control problem in Eq.~\eqref{eq:mppi_optimization} is solved using Monte-Carlo  approximation with sampling and an importance-weighted control update \cite{williams2017model}.
At each iteration, $M$ candidate control sequences are sampled through Gaussian perturbations around the nominal control sequence as
\begin{align}
\mathbf{U}^{m} = \bar{\mathbf{U}} + \boldsymbol{\epsilon}^{m}, \quad
\boldsymbol{\epsilon}^{m} \sim \mathcal{N} \left( \mathbf{0}, \boldsymbol{\Sigma} \right).
\label{eq:sampled_control}
\end{align}
Each candidate trajectory is propagated via $\mathbf{x}_{k+1}^{m} = f(\mathbf{x}_k^{m}, \mathbf{u}_k^{m}),$ and assigned the cost $J^m = J \left( \mathbf{X}^{m}, \mathbf{U}^{m} \right)$. The nominal control sequence is updated by the weighted average of the sampled control perturbations,
\begin{align}
    \bar{\mathbf{U}}
    &\leftarrow
    \bar{\mathbf{U}}
    +
    \sum_{m=1}^{M}
    w^m\boldsymbol{\epsilon}^{m}.
    \label{eq:mppi_control_update}
\end{align}
Here, $w^m$ is the normalized importance weight associated with sample $m$, defined as
{\small{
$$   w^m
    =
    {\exp\left(
    -(J^m-J_{\min})/\lambda
    \right)}/
    \left(
    \sum_{m=1}^{M}
    \exp\left(
    -(J^m-J_{\min})/\lambda
    \right) \right),$$ 
}}
\noindent 
where $J_{\min}=\min_{m\in\{1,\ldots,M\}}J^m$ is the minimum sampled cost, and $\lambda>0$ is the temperature parameter.
Finally, the first element of the nominal control sequence $\bar{\mathbf{U}}$ is selected as the nominal MPPI input:
$    \mathbf{u}^{\mathrm{mppi}}
    =
    \bar{\mathbf{u}}_0$.
Then, the nominal sequence is shifted forward for the next iteration:
$\bar{\mathbf{u}}_{k} \leftarrow \bar{\mathbf{u}}_{k+1}, k=0,\ldots,K-2.$

\subsection{Leader CBF-QP Safety Filter}
\label{subsec:cbf_qp_safety_filter}
The CBF-MPPI accounts for both physical and formation-induced virtual obstacles through the soft DCBF cost $J_{\mathrm{cbf}}(\mathbf{X})$ in Eq.\eqref{eq:follower_aware_cbf_soft_penalty}. As an additional execution-time safeguard against unfavorable sampling conditions, such as a deviated mean or limited samples, the nominal MPPI command $\mathbf{u}^{\mathrm{mppi}}$ is passed through a CBF-based quadratic program (QP) safety filter before execution, e.g.,~as in~\cite{yin2023shield}, to  enforce  safety, when feasible.
Specifically, the DCBF in Eq.~\eqref{eq:follower_aware_dcbf_safety_function} is recast as
\begin{align}
    h_{j,i}(\mathbf{x},t)
    =
    \left\|
    \mathbf{p}(\mathbf{x})
    -
    \tilde{\mathbf{p}}^o_{j,i}(t)
    \right\|_2^2
    -
    R_j^2.
    \label{eq:follower_aware_time_varying_hocbf}
\end{align}
Here $\tilde{\mathbf p}^{o}_{j,i}(t)$ is evaluated with $q_k$ frozen at its value at the current control step, i.e., $\tilde{\mathbf p}^{o}_{j,i}(t)=\mathbf p^{o}_j\!\big(t+iq_k\Delta t\big)$. Following the standard  CBF-QP formulation in \cite{ames2016control}, 
the safety condition can be shown to be affine in the control input and written as 
\begin{align}
    \mathbf{A}_{j,i}(\mathbf{x},t)\mathbf{u}
    \geq
    b_{j,i}(\mathbf{x},t),
    \label{eq_affine_constraint}
\end{align}
where $\mathbf{A}_{j,i}$ represents the control influence on the barrier
dynamics and $b_{j,i}$ collects the drift dynamics, obstacle-motion
terms, and CBF feedback.
The matrices $\mathbf{A}_{j,i}$ and $b_{j,i}$ are computed with $\tilde{\mathbf p}^{o}_{j,i}(t)$ treated as a known time signal.
The resulting affine safety constraint is then imposed in the filter, which selects the admissible control closest to the nominal MPPI command:
\begin{align}
    \mathbf{u}^{\mathrm{safe}}
    =
    \arg\min_{{\mathbf{u}\in\mathcal{U}}}
    \quad
    &
    \frac{1}{2}
    \left(
    \mathbf{u}
    -
    \mathbf{u}^{\mathrm{mppi}}
    \right)^{\top}
    \mathbf{W}
    \left(
    \mathbf{u}
    -
    \mathbf{u}^{\mathrm{mppi}}
    \right)
    \label{eq:formation_aware_hocbf_qp}\\
    \mathrm{subject\ to}
    \quad
    &
    \mathbf{A}_{j,i}(\mathbf{x},t)\mathbf{u}
    \geq
    b_{j,i}(\mathbf{x},t),\notag\\
    \qquad &
    j=1,\ldots,N_o,\quad i=0,\ldots,N_f,
    \label{eq:formation_aware_hocbf_qp_constraint}
\end{align}
where $\mathbf{W}\succ 0$ weights the deviation from the MPPI command.

\section{Implementation Issues}
\label{sec:results_discussion}
The effectiveness of the virtual obstacle (VO) approach and the system-level safety benefits of cohesive DSR tracking are evaluated for a platoon in two  dynamic obstacle-traversal scenarios: Scenario~I (with a single obstacle) and Scenario~II (with two clustered obstacles).

\subsection{Hardware System Setup}
\label{subsec:param_selection_hardware_system_setup}
\begin{figure}[!ht]
  \includegraphics[width=0.85\linewidth]{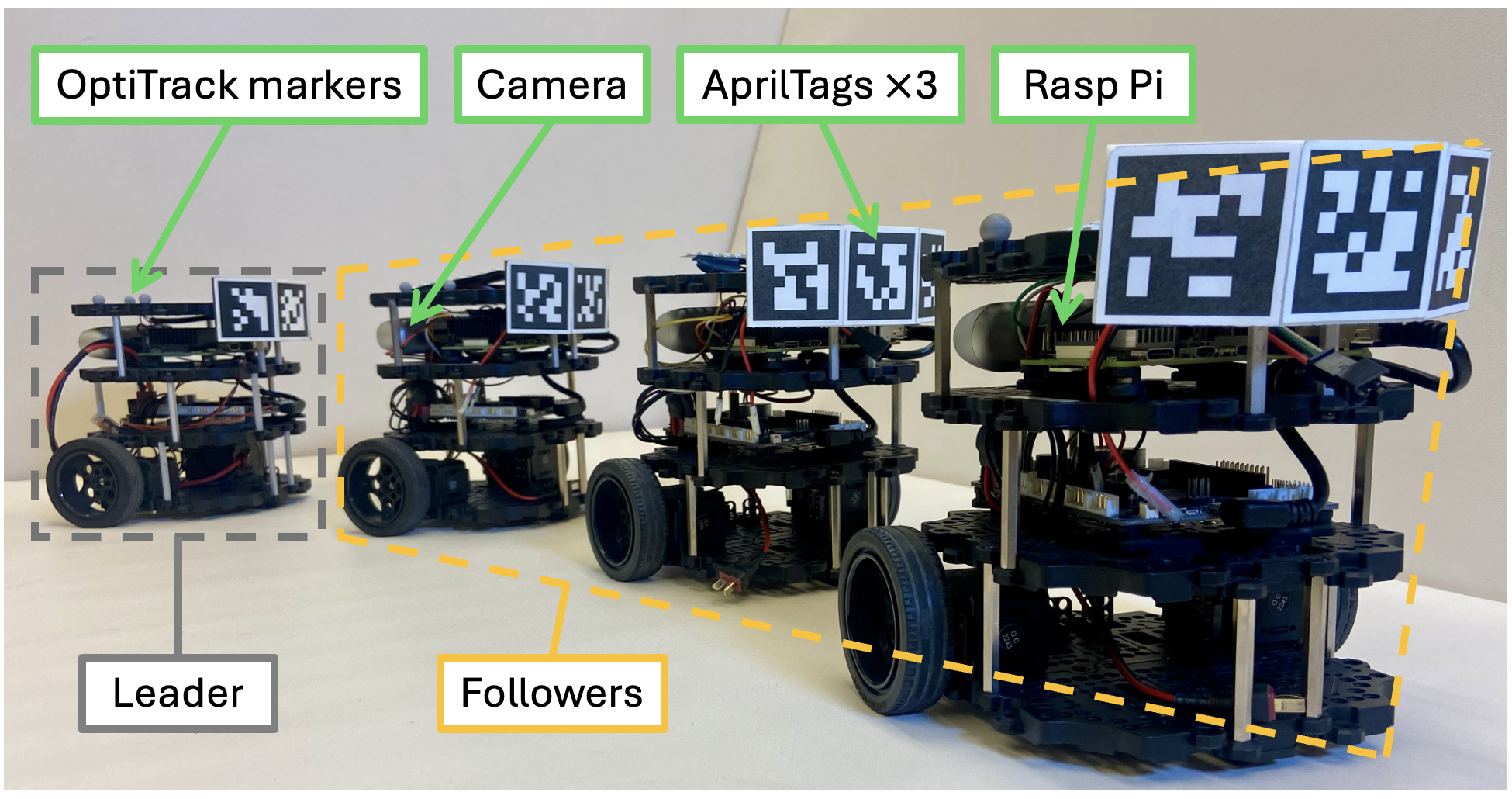}
  \centering
  \caption{ Hardware setup. The leader (gray dashed line) receives global position feedback from the OptiTrack motion-capture system, while the followers (yellow dashed line) maintain formation using forward-facing cameras to track AprilTags mounted on the rear of their predecessors. The three-tag configuration improves marker visibility at large relative bearing angles between robots.}
  \label{fig:hardware_system_setup}
\end{figure}

The proposed approach is experimentally validated on TurtleBot3 robots where the followers track the leader without inter-robot communication (using local observations of the predecessor), as shown in Fig.~\ref{fig:hardware_system_setup}. Each robot runs ROS Noetic on a Raspberry Pi 4B. The leader executes MPPI commands on a PC with an Intel Core i7-14900KF CPU at $30$~Hz using vectorized cost evaluation and motion-capture pose feedback. 
Meanwhile, the followers maintain formation using relative measurements from onboard Intel RealSense D435i cameras that detect AprilTags on their predecessor robots. The follower's global poses (based on each robot's initial pose) are estimated using an EKF that fuses odometry and IMU data, and the tracking controller runs at $25$~Hz.

\subsection{Leader Control Scheme and Obstacle Dynamics}
\label{subsec:leader_control_obstacle_dynamics}
 Consider dynamic unicycle models for the leader. Using forward Euler integration, the discrete-time dynamics is
\begin{equation}
\begin{aligned}
    x_{L,k+1} &= x_{L,k} + v_{L,k}\cos(\theta_{L,k})\Delta t,\\
    y_{L,k+1} &= y_{L,k} + v_{L,k}\sin(\theta_{L,k})\Delta t,\\
    \theta_{L,k+1} &= \theta_{L,k}+\omega_{L,k}\Delta t,\\
    v_{L,k+1} &= v_{L,k}+a_{L,k}\Delta t.
\end{aligned}
\label{eq:discrete_system_dynamics}
\end{equation}
where $\mathbf{x}_{k}=[x_{L,k},~y_{L,k},~\theta_{L,k},~v_{L,k}]^{\top}$, $\mathbf{p}_{k}=[x_{L,k},~y_{L,k}]^{\top}$, $\mathbf{u}_k=[a_{L,k},~\omega_{L,k}]^{\top}$, and $\Delta t$ is the sampling period.
Consider obstacle $j$ undergoing harmonic motion along a fixed unit direction $\mathbf{d}^o_j=[\cos\phi_j,~\sin\phi_j]^{\top}$, with $\|\mathbf{d}^o_j\|_2=1$. Let $A_j>0$ denote the oscillation amplitude and $V^o_{j,max}>0$ the maximum obstacle speed, with angular frequency $\Omega_j = V^o_{j,\mathrm{max}}/A_j.$
At prediction time $t_k=t_0+k\Delta t$, the obstacle position $\mathbf{p}^o_{j,k}=\mathbf{p}^o_j(t_k)=[x^o_j(t_k),~y^o_j(t_k)]^{\top}$ is modeled as
\begin{equation}
\begin{aligned}
    x^o_j(t_k)
    &=
    x^o_{j,0}
    +
    A_j\sin(\Omega_j t_k)\cos\phi_j,
    \\
    y^o_j(t_k)
    &=
    y^o_{j,0}
    +
    A_j\sin(\Omega_j t_k)\sin\phi_j.
\end{aligned}
\label{eq:harmonic_obstacle_position_discrete}
\end{equation}
The leader, assumed to know (or be able to estimate), at each time step $k$, the obstacle motion up to time steps $K + N_f \, q_k $,
uses the obstacle positions $\mathbf{p}^o_{j,k}$ to plan a system-level safe trajectory using the proposed CBF-MPPI controller while accounting for both the physical obstacles and their corresponding formation-induced virtual obstacles $\tilde{\mathbf{p}}^o_{j,k,i}$.



\subsection{Follower Formation Tracking}

The followers in the platoon track delayed positions along the estimated leader path (found using measurements of predecessors) using a cohesive DSR approach from \cite{Chang_2026}. Each follower $i$ is assumed to have the same dynamics, 
and tracks its predecessor $i-1$ along the leader path 
${{\cal{L}}}=\left[ {{\cal{L}}}_0, {{\cal{L}}}_1, \ldots, {{\cal{L}}}_k \right]$. The motion of follower $i$ along ${{\cal{L}}}$ is represented by the scalar arc-length coordinate $S_i(t)\in\mathcal{S}$. With proper input-output linearization and stable pole-zero cancellation, the longitudinal dynamics is reduced to the single-integrator form 
\begin{align}
    G_i(s)
    =
    \frac{S_i(s)}{v_i(s)}
    =
    \frac{1}{s},
    \label{eq:follower_single_integrator_dynamics}
\end{align}
where $v_i(t)=\dot S_i(t)$ is the velocity command along the path ${{\cal{L}}}$. For follower $i$, the desired tracking position is defined with
respect to its predecessor as
\begin{align}
    S^{des}_{i}(t)
    =
    S_{i-1}(t)-d_s,
    \label{eq:follower_desired_spacing_position}
\end{align}
and the corresponding tracking error
\begin{align}
    E_i(t)
    =
    S^{des}_{i}(t)-S_i(t)
    =
    S_{i-1}(t)-d_s-S_i(t),
    \label{eq:follower_spacing_error}
\end{align}
where $d_s>0$ is the nominal inter-robot spacing. A standard longitudinal tracking controller uses $\dot S_i(t)=k_p E_i(t)$. 
To improve tracking performance without any extra communication, DSR augments this controller using delayed local information:
\begin{align}
    \begin{split}
        \dot{S}_i(t)
        =
        &
        k_p E_i(t)
        +
        \frac{\beta_1}{\tau_d}
        \left(
        E_i(t)-E_i(t-\tau_d)
        \right)
        \\
        &+
        \frac{\beta_2}{\tau_d}
        \left(
        S_i(t)-S_i(t-\tau_d)
        \right),
    \end{split}
    \label{eq:follower_dsr_law}
\end{align}
where $k_p>0$ is the proportional gain, $\tau_d\geq\Delta t$ is the DSR delay, and $\beta_1,\beta_2\geq0$ are DSR gains. The DSR controller reduces to the baseline controller when $\beta_1=\beta_2=0$.
Combining the stable DSR longitudinal controller with the path-curvature-based orientation controller in \cite{de2002control}, the followers track the leader path $\cal{L}$ with sufficiently small lateral deviation. Consequently, the platoon followers induce VOs with time-index offsets $iq_k$, as defined in Eq.~\eqref{eq:temporal_virtual_obstacle}.
The index offset $q_k$ between consecutive robots, defined in Eq.~\eqref{eq_time_index_offset}, is determined by the velocity-dependent spacing adjustment
\begin{align}
    d(v_{L,k})
    &=
    \Big({1-\beta_2}/{k_p}\Big)v_{L,k},
    \label{eq:dsr_steady_state_error}
\end{align}
where $v_{L,k}$ denotes the leader speed at time step $k$, and the minimum speed threshold is set to $v_{\min}=0.03\,\mathrm{m/s}$.


\subsection{Formation Occupancy Tube}
\label{subsec:formation_occupancy_tube}
The discrete virtual obstacles (VOs), at $\tilde{\mathbf{p}}^o_{j,k,i}$ in Eq.~\eqref{eq:temporal_virtual_obstacle}, are densified 
to form a formation occupancy tube, referred to as the  VO tube. Let $g=0,\ldots,G$ denote the augmented occupancy index, and let $\delta>0$ denote the spacing between adjacent occupancy samples in prediction-index space. The corresponding VO centers are defined as
\begin{align}
    \tilde{\mathbf p}^{o}_{j,k,g}
    &=
    \mathbf p^{o}_{j,k+g\delta},
    \qquad
    \delta = \left\lceil {N_f q_k}/{G} \right\rceil .
    \label{eq:temporal_vo_tube}
\end{align}
The two endpoints of the occupancy tube are then given by
%
\begin{align}
    \tilde{\mathbf p}^{o}_{j,k,0}
    &=
    \mathbf p^{o}_{j,k}, \ \
    \tilde{\mathbf p}^{o}_{j,k,G}
    =
    \mathbf p^{o}_{j,k+G\delta}
    \approx
    \tilde{\mathbf p}^{o}_{j,k,N_f},
\end{align}
where $G\delta \geq N_f q_k$, ensuring that the tube extends at least to the last follower-induced VO. 
Without densification, an MPPI roll-out may pass between adjacent VOs and incur a low safety cost despite conflicting with the occupancy of a closely spaced platoon. Accordingly, the follower index $i=0,\ldots,N_f$ in Eqs.~\eqref{eq:follower_aware_cbf_soft_penalty} and \eqref{eq:formation_aware_hocbf_qp_constraint} is replaced by $g=0,\ldots,G$ to account for the entire occupancy tube, including the physical obstacle during leader trajectory planning.

\begin{remark}[Convex hull]
An alternative approach to the tube densification is to expand the obstacle to  the convex hull of the virtual obstacles (VOs), which can speed up the computation of potential conflict at the cost of enlarging the conflict area. 
\end{remark}

\subsection{Parameters}
\label{subsec_parametere}
\subsubsection{Leader CBF-MPPI parameters}
The proposed MPPI is tuned to balance computational efficiency and smooth local obstacle avoidance. It uses a control horizon of $K=150$ steps and $M=300$ sampled control sequences, with $\Sigma=\mathrm{diag}(0.25,1.0)$ and temperature parameter $\lambda=2.0$. The cost matrices are set as $\mathbf{Q}=\mathrm{diag}(0.1,0.1,0.01,0.01)$, $\mathbf{Q}_f=0.5\mathbf{Q}$, $\mathbf{R}=\mathrm{diag}(0.05,0.05)$, and $\mathbf{R}_{\Delta}=\mathrm{diag}(0.05,0.005)$. For the formation-aware DCBF cost $J_{\mathrm{cbf}}$, its  weighting factor and  class-$\mathcal{K}$ gain are $\rho_{\mathrm{cbf}}=10^4$ and $\gamma=0.5$, respectively.  The occupancy index is set to $G=15$ to construct a connected  VO tube.

\subsubsection{Leader CBF-QP safety filter} 
The leader is modeled by a dynamic unicycle model with input $\mathbf{u}=[a_L,\ \omega_L]^\top$, $h_{j,i}$ in Eq.~\eqref{eq:follower_aware_time_varying_hocbf} has relative degree two, and safety is enforced by the second-order condition 
\begin{equation}
\ddot{h}_{j,i} + k_1\dot{h}_{j,i} + k_0 h_{j,i} \geq 0, 
\label{eq_Ex_second_order_condition}
\end{equation}
where $k_0> 0,k_1>0$.
Let $h_{j,i}(\mathbf{x}_k,t_k)=\|\mathbf{e}\|_2^2-R_j^2$, from   Eq.~\eqref{eq:follower_aware_time_varying_hocbf}, with 
$\mathbf{e}=\mathbf{p}-\tilde{\mathbf{p}}^{o}_{j,i}(t)$, and let 
$\mathbf{c}=[\cos\theta_L,\ \sin\theta_L]^\top$ and
$\mathbf{c}^{\perp}=[-\sin\theta_L,\ \cos\theta_L]^\top$.
Then, the higher-order CBF condition in Eq.~\eqref{eq_Ex_second_order_condition} results in 
the following $\mathbf{A}_{j,i},  b_{j,i}$ in the safety condition Eq.~\eqref{eq_affine_constraint} \begin{equation}
  \mathbf{A}_{j,i}(\mathbf{x},t)=
  \begin{bmatrix} 2\,\mathbf{e}^\top\mathbf{c} & 2v_L\,\mathbf{e}^\top\mathbf{c}^{\perp} \end{bmatrix},
  \label{eq:A}
\end{equation}

\begin{equation}
  b_{j,i}(\mathbf{x},t)=
  -2\bigl\|v_L\,\mathbf{c}-\dot{\tilde{\mathbf{p}}}^{o}_{j,i}\bigr\|_2^2
  +2\,\mathbf{e}^\top\ddot{\tilde{\mathbf{p}}}^{o}_{j,i}
  -k_1\,\dot h_{j,i}
  -k_0\,h_{j,i}
  \label{eq:b}
\end{equation}
where
\begin{equation}
\begin{aligned}
\dot h_{j,i}& =2\,\mathbf{e}^\top\bigl(v_L\,\mathbf{c}-\dot{\tilde{\mathbf{p}}}^{o}_{j,i}\bigr),  \\ 
\ddot{h}_{j,i}
  & = \mathbf{A}_{j,i}(\mathbf{x},t)\,\mathbf{u}
  + 2\bigl\|v_L\,\mathbf{c}-\dot{\tilde{\mathbf{p}}}^{o}_{j,i}\bigr\|_2^2
  - 2\,\mathbf{e}^\top \ddot{\tilde{\mathbf{p}}}^{o}_{j,i},
  \end{aligned} 
\end{equation} 
\noindent 
and $v_L$ is the leader speed.
The derivatives $\dot{\tilde{\mathbf{p}}}^{o}_{j,i}$ and $\ddot{\tilde{\mathbf{p}}}^{o}_{j,i}$
are taken with $q_k$ frozen at its current value.
In implementation, the CBF-QP safety filter uses gains $k_0=k_1=4$ and the control-deviation weight matrix $\mathbf{W}=\mathrm{diag}(0.1,0.1)$. 
The QP constraint in Eq.~\eqref{eq_affine_constraint} is evaluated at each control step using the continuous-time derivatives $\dot h_{j,i}$ and $\ddot h_{j,i}$ with the applied command $\mathbf{u}^{\mathrm{safe}}$ held constant over $\Delta t$.

\subsubsection{Follower DSR parameters}
The cohesive DSR delay is set to $\tau_d=0.04\,\text{s}$, which matches  the control sampling period of follower $i$, $\Delta t_i=0.04\,\text{s}$. 
With $k_p=0.3$, the settling time is $4/k_p\approx13.3\,\text{s}$, substantially longer than $\Delta t_i$. The DSR gains $\beta_1=0.8$ and $\beta_2=0.92$ satisfy the stability conditions in \cite{Chang_2026} while achieving low steady-state error according to Eq.~\eqref{eq:dsr_steady_state_error}. Finally, the non-rigid platoon spacing is set to $d_s=0.25\,\text{m}$ to ensure reliable camera measurements.

\subsubsection{Obstacle parameters}
The obstacle parameters for Scenarios~I (single obstacle) and II (two-obstacle cluster) are provided in Table~\ref{tab:obstacle_parameter_settings}. For all cases, the leader is limited to a maximum speed of $V_{\max}=0.1~\mathrm{m/s}$, and each robot has radius $r_{\mathrm{rob}}=0.1~\mathrm{m}$.

\begin{table}[h]
    \centering
    \caption{Obstacle parameter settings for Scenarios~I and II.}
    \label{tab:obstacle_parameter_settings}
    \renewcommand{\arraystretch}{1.15}
    \setlength{\tabcolsep}{4pt}
    \begin{tabular}{c | c c c c c c}
        \specialrule{1.5pt}{0pt}{0pt}
        Scenario&
        $j$&
        $\mathbf{p}^o_j(t_0)$&
        $A_j$ [m]&
        $V^o_{j,\mathrm{max}}$ [m/s]&
        $\phi_j$ [rad]&
        $r^o_j$ [m] \\
        \hline\hline
        (I)&
        1&
        $[0.0,~-0.6]^\top$&
        $1.2$&
        $0.06$&
        $-\pi/6$&
        $0.1$\\
        \hline
        \multirow{2}{*}{(II)}&
        1&
        $[0.6,~0.0]^\top$&
        $1.2$&
        $0.06$&
        $-\pi/2$&
        $0.1$ \\
        \cline{2-7}
        &
        2&
        $[-0.6,~0.0]^\top$&
        $1.2$&
        $0.06$&
        $-\pi/2$&
        $0.1$\\
        \specialrule{1.5pt}{0pt}{0pt}
    \end{tabular}
\end{table}

\section{Results and Discussion}
\label{sec:results_discussion}
\subsection{Ablation analysis} \label{subsec:nonrigid_platoon_ablation}
Comparative simulations and experiments are conducted for an ablation study: (i)~with and without  formation-aware planning using a virtual-obstacle (VO) tube to assess the impact of using formation-aware planning
and (ii)~with and without cohesive DSR tracking (added to formation-aware planning) to assess the impact of augmenting formation-aware planning with cohesive DSR. 
%
%
%
%
\subsubsection{Formation-Aware Planning Enables 
Obstacle Avoidance}
\label{subsubsec:formation_aware_obstacle_avoidance}
\begin{figure}[!t]
    \centering
    \includegraphics[width=\linewidth]{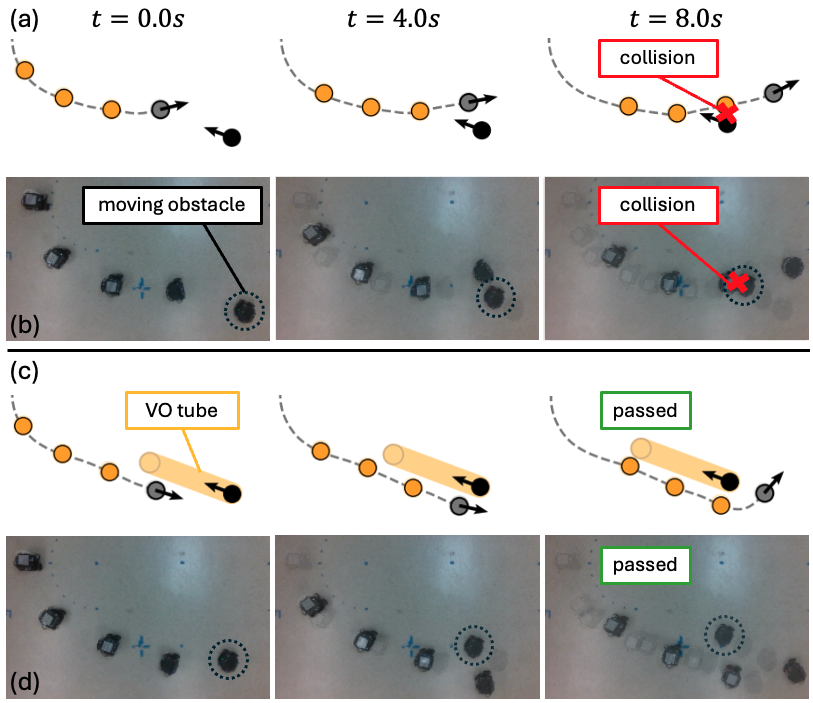}

    \caption{Simulation and experimental validation of non-rigid platoon navigation with non-cohesive follower tracking under obstacle Scenario I listed in Table \ref{tab:obstacle_parameter_settings}. CBF-MPPI without the virtual obstacle (VO) tube, resulting in follower collision: simulation  (a), and experiment (b).  Formation-aware CBF-MPPI with the VO tube, enabling collision-free platoon navigation: simulation  (c), and experiment (d).
    }
    \label{fig:non_rigid_platoon_sim}
\end{figure}

Incorporating  VO into CBF-MPPI allows the leader to plan safely for non-rigid follower platoon during navigation.
Without the  VO tube under obstacle Scenario I,  the leader remains collision-free, but the second follower collides with the obstacle at $t=8.0$~s as seen in simulation results in Fig.~\ref{fig:non_rigid_platoon_sim}(a) and experiment results in Fig.~\ref{fig:non_rigid_platoon_sim}(b).  In contrast, adding the  VO tube as a planning constraint guides the leader to deviate earlier and leave sufficient clearance for the platoon followers to pass safely, as shown in Fig.~\ref{fig:non_rigid_platoon_sim}(c) for simulation  and Fig.~\ref{fig:non_rigid_platoon_sim}(d) for experiment. 

\subsubsection{Formation-Aware Planning with Cohesive Formation Tracking Enhances System-Level Safety}
\label{subsubsec:cohesive_tracking_system_safety}
\begin{figure}[!t]
    \centering
    \includegraphics[width=\linewidth]{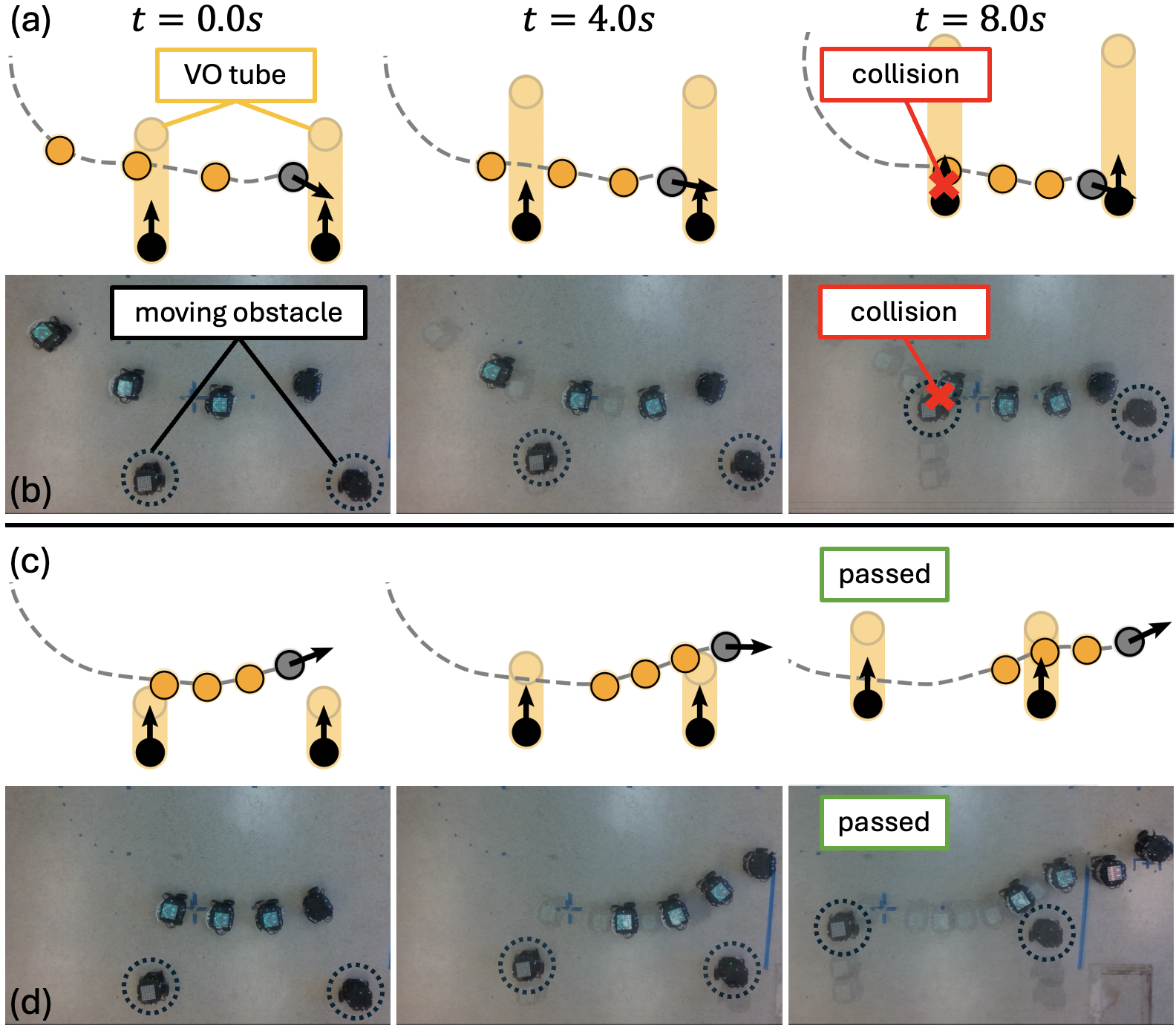}

    \caption{Simulation and experimental validation of enhanced system-level safety with cohesive DSR follower tracking in non-rigid platoon navigation under obstacle Scenario II listed in Table \ref{tab:obstacle_parameter_settings}: simulation (a), and experiment (b) without cohesive DSR, where leader speed variation induces follower collision; and with cohesive DSR,  enabling collision-free platoon navigation: simulation (c), and experiment (d). 
    }
    \label{fig:non_rigid_platoon_sim_2}
\end{figure}

Combining  VO tube with cohesive DSR follower tracking further enhances system-level safety. In the more clustered case, e.g. obstacle Scenario II in  Fig.~\ref{fig:non_rigid_platoon_sim_2}, two parallel harmonically moving obstacles, separated by $l=1.2$~m, create a clustered navigation window. With non-cohesive follower tracking, i.e., $\beta_1=\beta_2=0$, the increased platoon spacing in Fig.~\ref{fig:non_rigid_platoon_sim_2}(a) and (b) induces a longer VO tube, causing the leader to stop before the second obstacle. This stop, however, leaves the third follower exposed to the moving obstacle, resulting in a collision at $t=8.0$~s. In contrast, cohesive DSR tracking shortens the VO tube, allowing the leader to exploit a wider feasible passage window and guide the entire platoon through clustered obstacles without collision, as shown in Fig.~\ref{fig:non_rigid_platoon_sim_2}(c) and (d). A summary of the ablation analysis is provided in Table~\ref{tab:nonrigid_platoon_ablation_sum}.

\vspace{-0.1in}
\begin{table}[!ht]
    \centering
    \caption{Simulated ablation study 
    with and without virtual obstacle (VO) tube and cohesive DSR tracking.}
    \label{tab:nonrigid_platoon_ablation_sum}
    \renewcommand{\arraystretch}{1.15}
    \setlength{\tabcolsep}{4pt}
    \begin{tabular}{c | c c c c}
        \specialrule{1.5pt}{0pt}{0pt}
        Scenario &
        VO &
        DSR &
        Leader behavior &
        Outcome \\
        \hline\hline

        \multirow{2}{*}{\begin{tabular}[c]{c}
            (I)  Single \\ obstacle \end{tabular}} &
        $\times$ &
        $\times$ &
        \begin{tabular}[c]{c}
            No follower-aware  avoidance \end{tabular} &
        Collision \\
        \cline{2-5}

        &
        \checkmark &
        $\times$ &
        \begin{tabular}[c]{c}
            Conservative early  detour \end{tabular} &
        Safe \\
        \hline 

        \multirow{2}{*}{\begin{tabular}[c]{c}
            (II)  Clustered \\ obstacle \end{tabular}} &
        \checkmark &
        $\times$ &
        \begin{tabular}[c]{c}
            Stops before 
            second obstacle \end{tabular} &
        Collision \\
        \cline{2-5}

        &
        \checkmark &
        \checkmark &
        \begin{tabular}[c]{c}
            Maintains feasible 
            passage \end{tabular} &
        Safe \\

        \specialrule{1.5pt}{0pt}{0pt}
    \end{tabular}
\end{table}

\subsection{Cohesive tracking's impact on obstacle-traversal} 
\label{subsec:cohesive_tracking_platoon_performance}

\begin{figure}[!t]
    \centering
    \includegraphics[width=\linewidth]{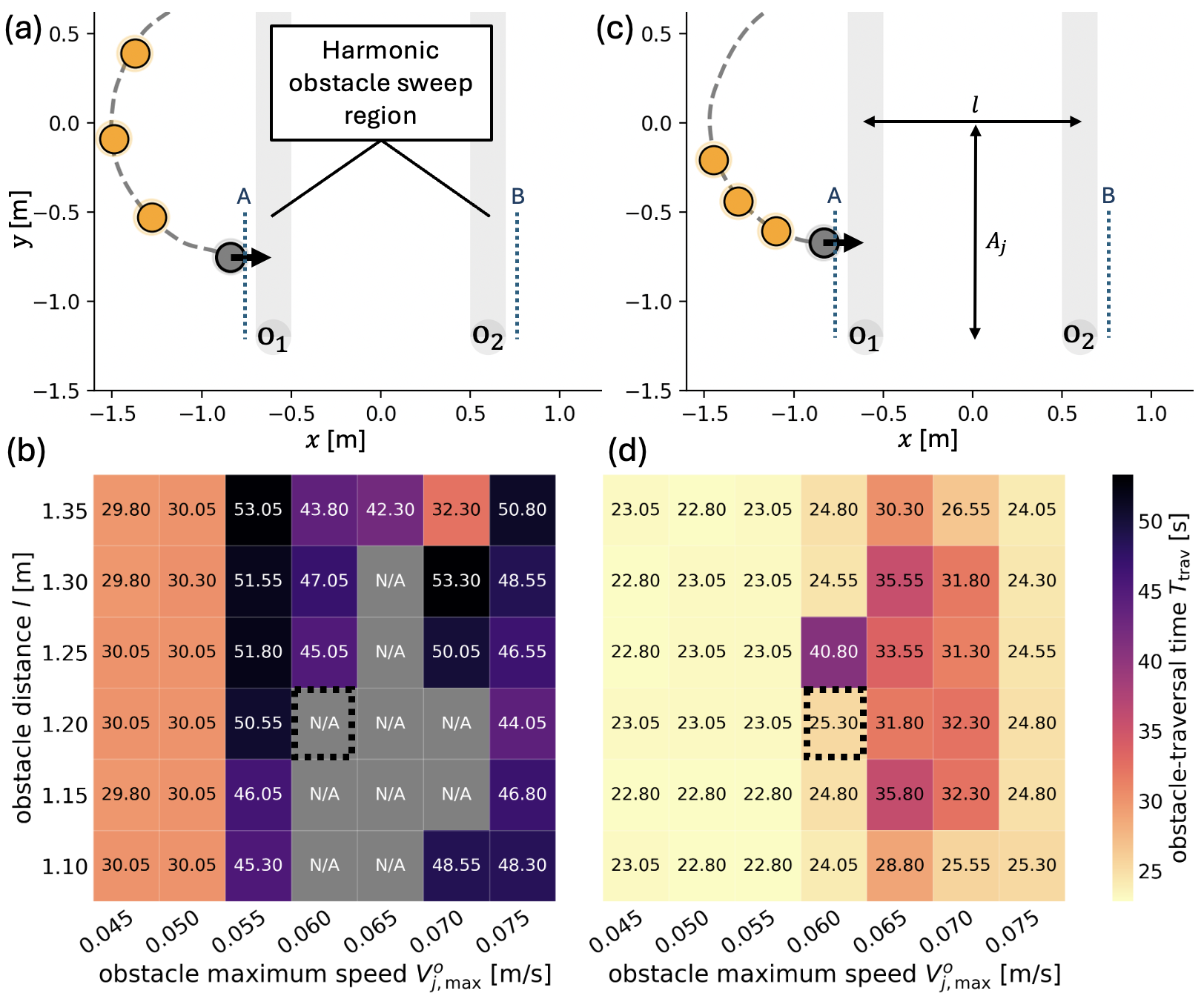}

    \caption{Navigation snapshots immediately before obstacle traversal time measurement begins (top row): (a) baseline formation tracking ($\beta_1=\beta_2=0$, without DSR) and (c) DSR formation tracking. Heatmaps of the measured obstacle traversal time for different combinations of obstacle maximum speed $V^o_{j,\mathrm{max}}$ and obstacle separation distance $l$ (bottom row): (b) baseline  formation tracking, where N/A indicates a follower–obstacle collision, and (d) DSR tracking. The dashed boxes in (b) and (d) highlight the case shown in Fig.~\ref{fig:non_rigid_platoon_sim_2}.
    }
    \label{fig:heatmap_P_DSR_combined}
\end{figure}

Multiple simulation variants of the obstacle Scenario~II (two obstacle cluster) are evaluated to assess the effectiveness of cohesive formation tracking. Specifically, the obstacle maximum speed $V^o_{j,\mathrm{max}}$ and obstacle separation distance $l$ are varied  as shown in Fig.~\ref{fig:heatmap_P_DSR_combined}. Performance is evaluated using two metrics: (a)~the follower-obstacle collision rate across 42 test cases and (b)~the platoon obstacle-traversal time, $T_{\mathrm{trav}}$,  measured from when the leader crosses the start line~A until the last follower crosses the end line~B, as shown in Fig.~\ref{fig:heatmap_P_DSR_combined}(a) and (c), and presented in Fig.~\ref{fig:heatmap_P_DSR_combined}(b) and (d).

Formation-aware planning benefits from cohesive DSR tracking in both metrics. Without DSR tracking, the platoon exhibits a collision rate of $23.8\%$ across the $42$ test cases, as indicated by the gray 'N/A' cells in Fig.~\ref{fig:heatmap_P_DSR_combined}(b). In contrast, DSR tracking achieves collision-free performance in all cases, with no gray 'N/A' cells in Fig.~\ref{fig:heatmap_P_DSR_combined}(d). 
Moreover, 
among the 32 cases that are collision-free without DSR, incorporating DSR reduces
the mean obstacle-traversal time by $39\%$ (per-case reduction $36.40 \pm 14.0\%$),
from $40.81 \pm 9.27$~s in Fig.~\ref{fig:heatmap_P_DSR_combined}(b) to $24.89 \pm 3.79$~s in Fig.~\ref{fig:heatmap_P_DSR_combined}(d)
(mean $\pm$ standard deviation over these 32 cases).
 This improvement results not only from the reduced overall platoon length, but also from fewer instances in which the leader must stop and wait for an obstacle to clear. This effect arises from the shorter  VO tube induced by DSR tracking, which enlarges the feasible passage window and reduces obstacle-induced leader stopping, as reflected by the abrupt color-transition boundaries in the heatmaps.

\section{Conclusion and Future Works}
This article presents a safe navigation framework for leader-follower robotic formations operating in dynamic obstacle environments without relying on inter-agent communication for coordination of collision avoidance. The leader generates system-level safe trajectories around moving obstacles using a novel formation-aware, model-predictive-path-integral (MPPI)  controller integrated with control barrier functions (CBFs), while the followers maintain formation cohesively through a delayed self-reinforcement (DSR) approach. Comparative simulations and experimental results demonstrate collision-free navigation in dynamic scenarios, along with reduced obstacle-traversal times. These findings highlight the potential of the proposed framework as a scalable solution for multi-agent systems operating in dynamic, communication-constrained environments.

Although the proposed framework promotes system-level safety, it does not provide unconditional safety guarantees. Because the discrete-time control barrier function (DCBF) term in MPPI is implemented as a soft penalty, and the execution-time CBF-based quadratic programming (CBF-QP) filter can become infeasible under limited formation maneuverability, rapidly moving obstacles, or geometrically infeasible passages, constraint violations may still occur. These challenges are further compounded by the local nature of CBF-MPPI and by the increasing number of virtual obstacle (VO) constraints for larger formations and denser environments. Future work could consider integrating global planners, such as rapidly exploring random trees (RRT),
to provide higher-level reasoning about feasible formation routes, while investigating occupancy-tube compression, reduced-order VO representations, selective active-obstacle screening, and parallel graphics processing unit (GPU)-based MPPI to improve scalability and real-time performance.

\bibliographystyle{IEEEtran}
\bibliography{references}  

@article{yin2023shield,
  title={Shield model predictive path integral: A computationally efficient robust mpc method using control barrier functions},
  author={Yin, Ji and Dawson, Charles and Fan, Chuchu and Tsiotras, Panagiotis},
  journal={IEEE Robotics and Automation Letters},
  volume={8},
  number={11},
  pages={7106--7113},
  year={2023},
  publisher={IEEE}
}

@inproceedings{huang2023obstacle,
  title={Obstacle avoidance for unicycle-modelled mobile robots with time-varying control barrier functions},
  author={Huang, Jihao and Liu, Zhitao and Zeng, Jun and Chi, Xuemin and Su, Hongye},
  booktitle={IECON 2023-49th Annual Conf. of the IEEE IES},
  pages={1--6},
  year={2023}
}

@article{rozewicz2025safe,
title = {Safe Lane Keeping with {MPPI and Control Barrier Functions}},
journal = {IFAC-PapersOnLine},
volume = {59},
number = {36},
pages = {1-6},
year = {2025},
note = {19th IFAC Workshop on Control Appl. of Optimisation CAO 2025},
issn = {2405-8963},
doi = {https://doi.org/10.1016/j.ifacol.2026.03.001},
author = {Maciej {R{\'o}{\.z}ewicz} and Krzysztof Kogut}
}

@INPROCEEDINGS{deng2025,
  author={Deng, Zihao and Gao, Peng and Jose, Williard Joshua and Reardon, Christopher and Wigness, Maggie and Rogers, John and Zhang, Hao},
  booktitle={2025 {ICRA}}, 
  title={Coordinated Multi-Robot Navigation with Formation Adaptation}, 
  year={2025},
  volume={},
  number={},
  pages={11384-11391},
  doi={10.1109/ICRA55743.2025.11128457}}

@INPROCEEDINGS{zhou2016,
  author={Zhou, Dingjiang and Schwager, Mac},
  booktitle={2016 {ICRA}}, 
  title={Assistive collision avoidance for quadrotor swarm teleoperation}, 
  year={2016},
  volume={},
  number={},
  pages={1249-1254},
  doi={10.1109/ICRA.2016.7487256}}

@Article{elkilany2021,
author={Elkilany, Basma Gh.
and Abouelsoud, A. A.
and Fathelbab, Ahmed M. R.
and Ishii, Hiroyuki},
title={A proposed decentralized formation control algorithm for robot swarm based on an optimized potential field method},
journal={Neural Computing and Appl.},
year={2021},
month={Jan},
day={01},
volume={33},
number={1},
pages={487-499},
issn={1433-3058},
}

@article{yasin2021,
title = {Swarm formation morphing for congestion-aware collision avoidance},
journal = {Heliyon},
volume = {7},
number = {8},
pages = {e07840},
year = {2021},
issn = {2405-8440},
author = {Jawad N. Yasin and Mohammad-Hashem Haghbayan and Muhammad Mehboob Yasin and Juha Plosila},
}

@INPROCEEDINGS{chen2010,
  author={Chen, Zhifu and Chu, Tianguang and Zhang, Jianlei},
  booktitle={49th IEEE {CDC}}, 
  title={Swarm splitting and multiple targets seeking in multi-agent dynamic systems}, 
  year={2010},
  volume={},
  number={},
  pages={4577-4582},
  doi={10.1109/CDC.2010.5717423}}

@INPROCEEDINGS{doodeman2025,
  author={Doodeman, Sander and Tang, Zhiqi and Jacinto, Marcelo and Cunha, Rita and Silvestre, Carlos},
  booktitle={2025 IEEE {CCTA}}, 
  title={Leader-Follower Formation Tracking Control of Quadrotor UAVs Using Bearing Measurements}, 
  year={2025},
  volume={},
  number={},
  pages={970-975},
  doi={10.1109/CCTA53793.2025.11151316}}

@article{dehghani2016,
author = {Dehghani, Mohammad A. and Menhaj, Mohammad B.},
title = {Communication free leader-follower formation control of unmanned aircraft systems},
year = {2016},
issue_date = {June 2016},
publisher = {North-Holland Publishing Co.},
address = {NLD},
volume = {80},
number = {C},
issn = {0921-8890},
journal = {Robot. Auton. Syst.},
month = jun,
pages = {69–75},
numpages = {7},
}

@INPROCEEDINGS{wang2016,
  author={Wang, Li and Ames, Aaron and Egerstedt, Magnus},
  booktitle={2016 American Control Conf. (ACC)}, 
  title={Safety barrier certificates for heterogeneous multi-robot systems}, 
  year={2016},
  volume={},
  number={},
  pages={5213-5218},
  doi={10.1109/ACC.2016.7526486}}

@ARTICLE{mestres2024,
  author={Mestres, Pol and Nieto-Granda, Carlos and {Cort{\'e}s}, Jorge},
  journal={IEEE Robotics and Automation Letters}, 
  title={Distributed Safe Navigation of Multi-Agent Systems Using Control Barrier Function-Based Controllers}, 
  year={2024},
  volume={9(7)},
  pages={6760-6767},
  doi={10.1109/LRA.2024.3414268}}

@INPROCEEDINGS{butler2024,
  author={Butler, Brooks A. and Leung, Chi Ho and {Par{\'e}}, Philip E.},
  booktitle={2024 European Control Conf. (ECC)}, 
  title={Collaborative Safe Formation Control for Coupled Multi-Agent Systems}, 
  year={2024},
  volume={},
  number={},
  pages={3410-3415},
  doi={10.23919/ECC64448.2024.10590880}}

@INPROCEEDINGS{tang2023,
  author={Tang, Zhiqi and Cunha, Rita and Hamel, Tarek and Silvestre, Carlos},
  booktitle={2023 62nd IEEE {CDC}}, 
  title={Constructive Barrier Feedback for Collision Avoidance in Leader-Follower Formation Control}, 
  year={2023},
  volume={},
  number={},
  pages={368-374},
  doi={10.1109/CDC49753.2023.10383311}}

@INPROCEEDINGS{tao2022,
  author={Tao, Chuyuan and Yoon, Hyung-Jin and Kim, Hunmin and Hovakimyan, Naira and Voulgaris, Petros},
  booktitle={2022 IEEE 61st {CDC}}, 
  title={Path Integral Methods with Stochastic Control Barrier Functions}, 
  year={2022},
  volume={},
  number={},
  pages={1654-1659},
  doi={10.1109/CDC51059.2022.9993190}}

@INPROCEEDINGS{rabiee2025,
  author={Rabiee, Pedram and Hoagg, Jesse B.},
  booktitle={2025 IEEE 64th {CDC}}, 
  title={Guaranteed-Safe MPPI Through Composite Control Barrier Functions for Efficient Sampling in Multi-Constrained Robotic Systems}, 
  year={2025},
  volume={},
  number={},
  pages={5515-5520},
  doi={10.1109/CDC57313.2025.11312129}}

@INPROCEEDINGS{das2025spatiotemporal,
  author={Das, Ratnangshu and Bakshi, Pranav and Jagtap, Pushpak},
  booktitle={2025 European Control Conf. (ECC)}, 
  title={Control Barrier Functions for Prescribed-Time Reach-Avoid-Stay Tasks using Spatiotemporal Tubes}, 
  year={2025},
  volume={},
  number={},
  pages={398-403},
  doi={10.23919/ECC65951.2025.11186887}}

@article{Chang_2026, 
    title={Human-Led Decentralized Constant-Spacing Robot Platoons Without Communication}, 
    ISSN={2377-3774}, 
    journal={IEEE Robotics and Automation Letters}, publisher={Institute of Electrical and Electronics Engineers (IEEE)}, 
    author={Chang, Henry and Lin, Yudong and Devasia, Santosh}, 
    year={2026}, 
    pages={1–8},
}

@article{lin2023constant,
  title={Constant-spacing connected platoons with robustness to communication delays},
  author={Lin, Yudong and Tiwari, Anuj and Fabien, Brian and Devasia, Santosh},
  journal={IEEE Trans. on Intelligent Trans. Sys.},
  volume={24},
  number={3},
  pages={3370--3382},
  year={2023},
  publisher={IEEE}
}

@article{williams2017model,
  title={Model predictive path integral control: From theory to parallel computation},
  author={Williams, Grady and Aldrich, Andrew and Theodorou, Evangelos A},
  journal={Journal of Guidance, Control, and Dynamics},
  volume={40},
  number={2},
  pages={344--357},
  year={2017},
  publisher={American Institute of Aeronautics and Astronautics}
}

@article{devasia2020cohesive,
  title={Cohesive networks using delayed self reinforcement},
  author={Devasia, Santosh},
  journal={Automatica},
  volume={112},
  pages={108699},
  year={2020},
  publisher={Elsevier}
}

@ARTICLE{ames2016control,
  author={Ames, Aaron D. and Xu, Xiangru and Grizzle, Jessy W. and Tabuada, Paulo},
  journal={IEEE Trans. on Automatic Control}, 
  title={Control Barrier Function Based Quadratic Programs for Safety Critical Systems}, 
  year={2017},
  volume={62},
  number={8},
  pages={3861-3876},
  doi={10.1109/TAC.2016.2638961}}

@inproceedings{ferraro2023multi,
  title={Multi-drone systems for search and rescue operations: problems, technical solutions and open issues},
  author={Ferraro, Alessia and Nardi, Vito and D’Amato, Egidio and Notaro, Immacolata and Scordamaglia, Valerio},
  booktitle={2023 IEEE Int. Workshop on Tech. for Defense and Security (TechDefense)},
  pages={159--164},
  year={2023},
  organization={IEEE}
}

@article{fiengo2019distributed,
  title={Distributed robust PID control for leader tracking in uncertain connected ground vehicles with V2V communication delay},
  author={Fiengo, Giovanni and Lui, Dario Giuseppe and Petrillo, Alberto and Santini, Stefania and Tufo, Manuela},
  journal={IEEE/ASME Trans. on Mechatronics},
  volume={24},
  number={3},
  pages={1153--1165},
  year={2019},
  publisher={IEEE}
}

@INPROCEEDINGS{benevento2020multi,
  author={Benevento, Alessia and Santos, María and Notarstefano, Giuseppe and Paynabar, Kamran and Bloch, Matthieu and Egerstedt, Magnus},
  booktitle={2020 {ICRA}}, 
  title={Multi-Robot Coordination for Estimation and Coverage of Unknown Spatial Fields}, 
  year={2020},
  volume={},
  number={},
  pages={7740-7746},
  doi={10.1109/ICRA40945.2020.9197487}}

@inproceedings{yu2015autonomous,
  title={Autonomous formation selection for ground moving multi-robot systems},
  author={Yu, Shuang and Barca, Jan Carlo},
  booktitle={2015 IEEE Int. Conf. on Advanced Intelligent Mechatronics (AIM)},
  pages={54--59},
  year={2015},
  organization={IEEE}
}

@article{moreira2024controlling,
  title={Controlling a virtual structure involving a UAV and a UGV for warehouse inventory},
  author={Moreira, Mauro S{\'e}rgio Mafra and Villa, Daniel Khede Dourado and Sarcinelli-Filho, M{\'a}rio},
  journal={Journal of Intelligent \& Robotic Systems},
  volume={110},
  number={3},
  pages={121},
  year={2024},
  publisher={Springer}
}

@article{beaver2024constraint,
  title={A constraint-driven approach to line flocking: The V formation as an energy-saving strategy},
  author={Beaver, Logan E and Kroninger, Christopher and Dorothy, Michael and Malikopoulos, Andreas A},
  journal={IEEE Trans. on Control of Network Systems},
  volume={12},
  number={1},
  pages={438--449},
  year={2024},
  publisher={IEEE}
}

@inproceedings{akram2017security,
  title={Security, privacy and safety evaluation of dynamic and static fleets of drones},
  author={Akram, Raja Naeem and Markantonakis, Konstantinos and Mayes, Keith and Habachi, Oussama and Sauveron, Damien and Steyven, Andreas and Chaumette, Serge},
  booktitle={2017 IEEE/AIAA 36th Digital Avionics Systems Conf. (DASC)},
  pages={1--12},
  year={2017},
  organization={IEEE}
}

@article{van2023vehicular,
  author  = {Liam Van Der Heijden and Songbo Li and F. Kargl},
  title   = {Vehicular Platoon Communication: Architecture, Security Threats and Open Challenges},
  journal = {Sensors},
  volume  = {23},
  number  = {1},
  pages   = {134},
  year    = {2023},
  doi     = {10.3390/s23010134}
}

@article{gielis2022critical,
  author  = {Jennifer Gielis and Ajay Shankar and Amanda Prorok},
  title   = {A Critical Review of Communications in Multi-Robot Systems},
  journal = {Current Robotics Reports},
  volume  = {3},
  pages   = {213--225},
  year    = {2022},
  doi     = {10.1007/s43154-022-00090-9}
}

@article{zavlanos2013network,
  author  = {Michael M. Zavlanos and Alejandro Ribeiro and George J. Pappas},
  title   = {Network Integrity in Mobile Robotic Networks},
  journal = {IEEE Trans. on Automatic Control},
  volume  = {58},
  number  = {1},
  pages   = {3--18},
  year    = {2013},
  doi     = {10.1109/TAC.2012.2203215}
}

@inproceedings{ahmadi2019safe,
  title={Safe policy synthesis in multi-agent POMDPs via discrete-time barrier functions},
  author={Ahmadi, Mohamadreza and Singletary, Andrew and Burdick, Joel W and Ames, Aaron D},
  booktitle={2019 IEEE 58th {CDC}},
  pages={4797--4803},
  year={2019},
  organization={IEEE}
}

@phdthesis{Henry_phd_2026,
    author  = {Chang, Henry},
    title   = {Communication-Free Formation Control and Safe Navigation of Multi-Robot Systems},
    school  = {Dept. of Mechanical Engineering, University of Washington},
    address = {Seattle, WA, USA},
    year    = {2026},
    type    = {Ph.D. dissertation}
}

@article{de2002control,
  title={Control of wheeled mobile robots: An experimental overview},
  author={De Luca, Alessandro and Oriolo, Giuseppe and Vendittelli, Marilena},
  journal={RAMSETE: articulated and mobile robotics for services and technologies},
  pages={181--226},
  year={2002},
  publisher={Springer}
}

\end{document}